%% file: main.tex
\documentclass[10pt]{article}
\usepackage[preprint]{tmlr}
\usepackage{amsmath,amssymb,amsthm,bm,mathtools}
\usepackage{graphicx,booktabs,tabularx,array,multirow}
\usepackage{microtype}
\usepackage{float}
\floatstyle{ruled}
\newfloat{algorithm}{tbp}{loa}
\floatname{algorithm}{Algorithm}
\usepackage{placeins,needspace}
\usepackage{hyperref,url}
\hypersetup{colorlinks=false,pdfauthor={Mshari Alsirhni, Senjian An, Ling Li, Qilin Li},pdfborder={0 0 0},pdftitle={One Flow, Two Tasks: Direct Classification from Class-Structured Flow Matching}}
\newcommand{\R}{\mathbb{R}}
\newcommand{\E}{\mathbb{E}}
\newcommand{\Prob}{\mathbb{P}}
\newcommand{\Normal}{\mathcal{N}}
\newcommand{\Lfm}{\mathcal{L}_{\mathrm{FM}}}
\newcommand{\Lep}{\mathcal{L}_{\mathrm{EP}}}
\newcommand{\norm}[1]{\left\lVert#1\right\rVert}

\DeclareMathOperator*{\argmin}{arg\,min}
\DeclareMathOperator*{\argmax}{arg\,max}

\newtheorem{proposition}{Proposition}
\newtheorem{corollary}[proposition]{Corollary}
\title{One Flow, Two Tasks: Direct Classification\\from Class-Structured Flow Matching}
\author{\name Mshari Alsirhni$^{1,2}$, Senjian An$^{1}$, Ling Li$^{1}$, and Qilin Li$^{1}$\\[3pt]
\normalfont\small
$^{1}$School of Electrical Engineering, Computing and Mathematical Sciences,\\
Curtin University, Bentley, Western Australia 6102, Australia\\[2pt]
$^{2}$Information Technology Department, College of Computing and Informatics,\\
Saudi Electronic University, Riyadh, Saudi Arabia}
\begin{document}
\raggedbottom
\maketitle
\begin{abstract}
For linear interpolation, the least-squares velocity target at the data endpoint is the image minus the conditional mean of the source given that image. Under independent sampling, this mean is constant. We use class-dependent source coupling to turn this identity into a classification mechanism. A label-independent velocity network is paired with fixed Gaussian source components whose means form a regular simplex; labels determine the class-specific source centres and endpoint targets, but are not inputs to the network. Subtracting the optimal endpoint prediction from an image yields the posterior-weighted mean of the class centres. The regular-simplex geometry allows class posterior probabilities to be recovered from this conditional mean, leading to a classifier that requires only one velocity evaluation, without a multi-step inverse ODE solve or an additional learned classification head. Since continuous time sampling assigns zero probability to the endpoint, we supplement the flow-matching loss with an explicit endpoint loss. The endpoint loss encourages the velocity-based prediction to approach the corresponding class centre, while the flow-matching loss trains the same velocity field for image generation. Experiments on MNIST and CIFAR-10 yield classification accuracies of 99.08\% and 83.20\%, respectively, together with FID scores of 5.24 (FID-10K) and 28.98 (Clean-FID-50K), demonstrating the capability of a single velocity network to perform both image classification and generation.
\end{abstract}
\input{sections/01_introduction}
\input{sections/02_related_work}
\input{sections/03_endpoint_identity}
\input{sections/04_classification}
\input{sections/05_learning}
\input{sections/05_experiments}
\input{sections/07_conclusions}
\bibliographystyle{plainnat}
\bibliography{references}
\input{sections/08_appendix}
\end{document}

%% file: sections/01_introduction.tex
\section{Introduction}
Flow matching learns a time-dependent velocity field for transporting a simple source distribution to a data distribution \citep{lipman2023flow,tong2024cfm}. Generation uses this field by solving an ordinary differential equation (ODE). We investigate whether image recognition can be performed directly from a single network estimate of the endpoint regression target $v^*(x,1)$. Let $Z$ and $X$ denote the source and data random variables, respectively, and consider the linear interpolation $X_t=(1-t)Z+tX$, where $t=0$ corresponds to the source and $t=1$ to the data. The least-squares optimal velocity at the data endpoint is $v^*(x,1)=x-\E[Z\mid X=x]$. Consequently, subtracting the optimal endpoint velocity from the data point yields the conditional expectation of the source, $x-v^*(x,1)=\E[Z\mid X=x]$, which reduces to the source mean when $Z$ and $X$ are independent.

In conventional flow matching, the source is typically a single Gaussian distribution sampled independently of the data. Consequently, the conditional expectation $\E[Z\mid X=x]$ is constant and provides no discriminative information about the data point. This observation motivates us to replace the single Gaussian with a Gaussian mixture, where each component is associated with a different data class. During training, each labelled image is paired with a source sample drawn from the Gaussian component corresponding to its class. The source and image are sampled independently within each class. Let $Y$ denote the class label and $\mu_k$ the source centre associated with class $k$. Under this class-dependent coupling, we obtain
\begin{equation}
 b^*(x)=x-v^*(x,1)=\E[Z\mid X=x]=\E[\mu_Y\mid X=x].
 \label{eq:intro_identity}
\end{equation}
Thus, subtracting the optimal endpoint velocity from the data point yields the posterior expectation of its class centre. By arranging the source centres as the vertices of a regular simplex, we can recover class posterior probabilities from this expectation. This leads to a direct classification rule that requires only one evaluation of the velocity network, without a multi-step inverse ODE solve or an additional learned classification head.

Although the optimal endpoint velocity provides a theoretical basis for classification, conventional flow matching does not explicitly optimize the velocity at the data endpoint, since the exact endpoint has zero probability under continuous time sampling. To improve classification, we introduce an additional endpoint loss that encourages the difference between an image and its predicted endpoint velocity to approach the corresponding class centre. By combining this loss with the standard flow-matching loss, we train a single velocity network for both image classification and generation. The endpoint target is deterministic, as the source noise can be averaged out without changing the population-optimal endpoint prediction.

\begin{figure}[t]
\centering
\includegraphics[width=\textwidth]{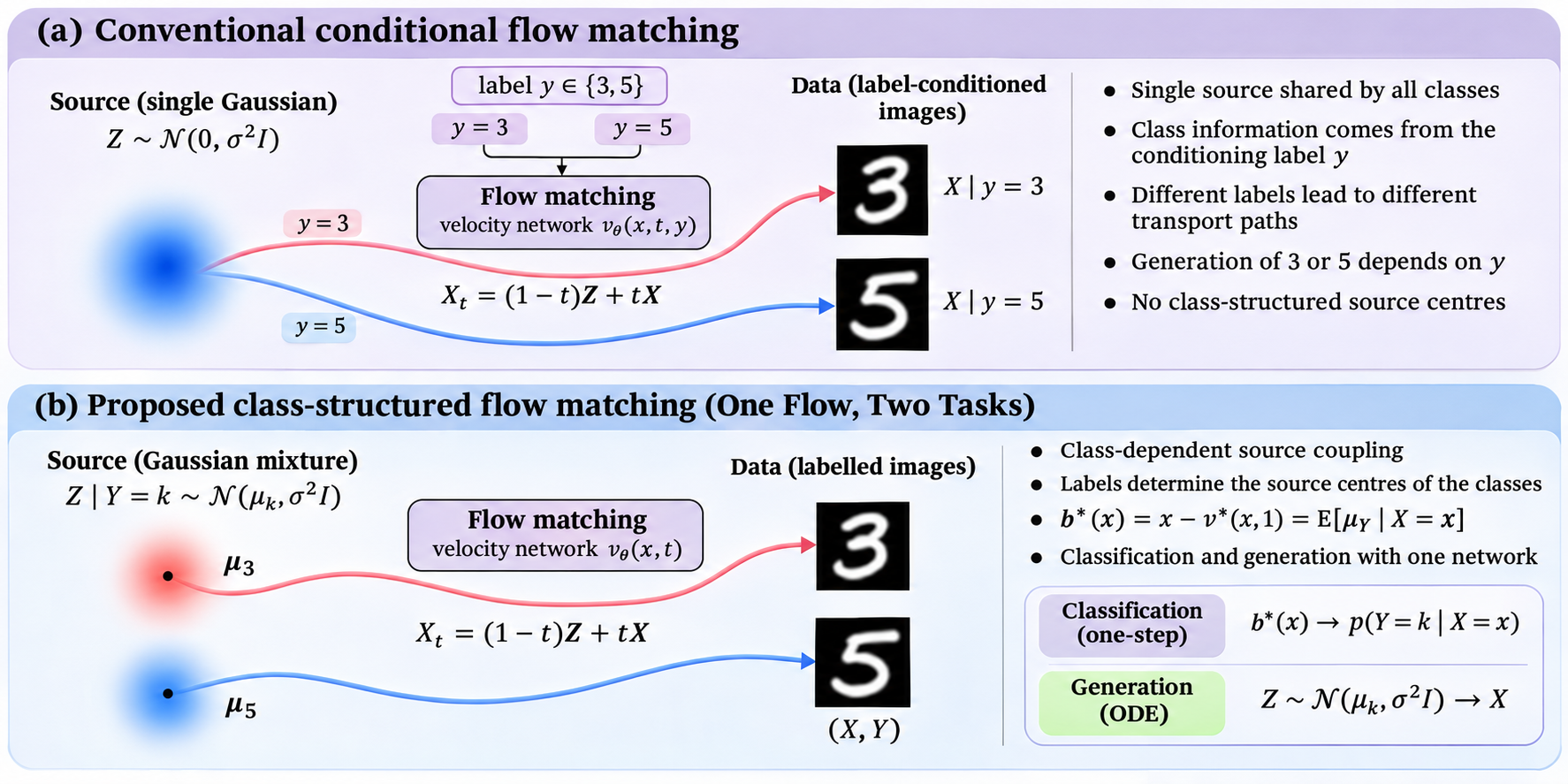}
\caption{Comparison between conventional class-conditioned flow matching and the proposed class-structured flow matching. (a) Conventional class-conditioned flow matching uses a common Gaussian source distribution and provides the class label as an input to the velocity network. (b) The proposed method associates each class with a Gaussian source component and uses a label-independent velocity network. Classification is performed directly from the predicted velocity at the data endpoint, while image generation is performed by integrating the same velocity field from a selected class-associated source component. The class assignments of generated samples are illustrative, not guaranteed. Curved arrows illustrate learned ODE trajectories; the displayed linear interpolation defines the training paths.}
\label{fig:framework}
\end{figure}

For image generation, we sample from the Gaussian source component associated with the desired class and integrate the learned velocity field from the source to the data endpoint. For image classification, we evaluate the same velocity network directly at the data endpoint and determine the class from the resulting estimate of the class centre. Thus, the proposed framework performs both image generation and classification using a single velocity network, without requiring separate networks for the two tasks. Figure~\ref{fig:framework} illustrates this framework and compares it with conventional class-conditioned flow matching.

We evaluate the proposed method on MNIST and CIFAR-10 for both image classification and generation. The proposed method achieves classification accuracies of 99.08\% and 83.20\%, respectively, with corresponding FID scores of 5.24 (FID-10K) and 28.98 (Clean-FID-50K). Both tasks are performed using the same trained network for each dataset. In addition, we investigate the effects of source variance, endpoint supervision and image augmentation on classification accuracy and generation quality. In the repeated MNIST run, direct classification and 50-step inverse integration agreed on 99.83\% of test images. Direct classification was approximately 197 times faster in this benchmark. We also assess how often generated images match the requested class.

\Needspace{5\baselineskip}
The main contributions of this paper are as follows:
\begin{enumerate}
\item \textbf{Endpoint velocity analysis.} We establish the relationship between the optimal endpoint velocity in flow matching and the conditional expectation of the source. By introducing class-dependent source coupling and regular-simplex source centres, we show how class posterior probabilities can be recovered from the optimal endpoint velocity.
\item \textbf{Unified image classification and generation.} We develop a class-structured flow-matching framework that combines standard flow matching with an explicit endpoint loss, enabling image classification through a single velocity-network evaluation while retaining the image generation capability of the same network. Using established simplex-coding theory, we relate classification error to endpoint prediction error.
\item \textbf{Experimental investigation.} We demonstrate the effectiveness of the proposed framework on MNIST and CIFAR-10 and examine the observed classification--generation tradeoffs across source scales, endpoint-supervised training and image augmentation.
\end{enumerate}

%% file: sections/02_related_work.tex
\section{Related work}
\paragraph{Flow matching and continuous transport.}
Flow matching learns a marginal velocity field through regression against conditional probability-path velocities, without an ODE solve inside each training update \citep{lipman2023flow}. Conditional flow matching admits more general couplings, including minibatch optimal-transport schemes \citep{tong2024cfm}. Rectified flow also regresses velocities along interpolating paths \citep{liu2023rectified}. Our construction uses an independent source draw \emph{within each class} and a single label-independent network. Unlike class-conditioned velocity networks, our network receives only the current state and time, with class information introduced through source--data pairing and endpoint supervision.

\paragraph{Inverse-flow recognition.}
Inverse-flow-based recognition evaluates whether a data observation maps to a source region associated with a candidate class. For example, \citet{alsirhni2026inverse} examine candidate-conditioned inverse flows and spectral and structural descriptors for medical image classification. In contrast, our method estimates the posterior expectation of the class centre directly from the velocity at the data endpoint, without multi-step inversion or an additional learned classifier.

\paragraph{Multiclass learning with simplex coding.}
The regular simplex has been studied as a label representation for multiclass least-squares learning. \citet{mroueh2012simplex} establish Bayes consistency of simplex decoding and a comparison inequality relating excess classification risk to excess regression risk. These results provide the classification-theoretic foundation for our geometric readout. The distinct connection developed here is that class-dependent source pairing in flow matching makes the data-endpoint velocity yield precisely the conditional mean of the simplex label representation, allowing the same velocity network to be used for recognition and generation.

\paragraph{Shared generative and discriminative models.}
Joint energy models relate classifiers to learned joint image--label distributions \citep{grathwohl2020jem}. FlowGMM uses Gaussian-mixture latent components and an invertible normalizing flow for semi-supervised learning \citep{izmailov2020flowgmm}. For generation, \citet{issachar2025conditional} design condition-specific priors, and \citet{luo2026multimodal} couple source mixture components to target modes. We use the class-dependent coupling to recover the posterior mean of a simplex code from the \emph{data-endpoint velocity}.

\paragraph{Related unified flow-matching methods.}
Symmetrical Flow Matching combines generation, segmentation and classification, including one-step discriminative inference. \citet[Table~3]{caetano2026symmflow} report one-step accuracies of 99.3\% on MNIST and 88.2\% on CIFAR-10. Differences in architecture and training preclude a controlled comparison. Joint Flow Matching also studies dual generative and discriminative roles in a coupled flow \citep{mcalister2026joint}. In our formulation, the same field generates images by integration and classifies them by a fixed simplex decoding rule at the endpoint. Table~\ref{tab:related_mechanisms} summarizes the mechanisms used by these approaches.

\begin{table}[htbp]
\centering\small
\caption{Comparison of related approaches to unified generation and classification.}
\label{tab:related_mechanisms}
\begin{tabularx}{\textwidth}{@{}p{0.13\textwidth}*{3}{>{\raggedright\arraybackslash}X}@{}}
\toprule
Formulation & Where labels enter & Recognition mechanism & Relationship to generation\\
\midrule
FlowGMM & Gaussian-mixture latent components & Shared invertible map and component posterior & Likelihood-based generative/discriminative model\\
SymmFlow & Semantic labels or masks in a symmetric formulation & Discriminative direction, including one-step inference & Symmetric generative/discriminative learning\\
Joint FM & Variables assigned opposite endpoint roles & Conditional inference in a joint flow & Consistency under a common joint model\\
This work & Class-coupled source samples and endpoint targets & Fixed scores of $x-v_\theta(x,1)$ & Shared velocity network for direct classification and ODE-based generation\\
\bottomrule
\end{tabularx}
\end{table}

%% file: sections/03_endpoint_identity.tex
\section{The velocity at the data endpoint}
\label{sec:endpoint_identity}

Let $X\in\R^d$ and $Z\in\R^d$ denote a data sample and a source sample with finite second moments. We use the linear interpolation
\begin{equation}
 X_t=(1-t)Z+tX,\qquad \frac{dX_t}{dt}=X-Z,\qquad 0\leq t\leq1,
 \label{eq:path}
\end{equation}
so that time runs from the source to the data. For a continuous time distribution $\rho$ on $[0,1]$, sampled independently of $(X,Z)$, the flow-matching objective is
\begin{equation}
 \Lfm(\theta;\rho)=\E_{(X,Z),\,t\sim\rho}
 \left[\frac1d\norm{v_\theta(X_t,t)-(X-Z)}^2\right].
 \label{eq:fm}
\end{equation}
The corresponding population regression target is the conditional mean
\begin{equation}
 v^*(u,t)=\E[X-Z\mid X_t=u].
 \label{eq:marginal}
\end{equation}
Under the usual regularity conditions, this velocity field transports the source distribution to the data distribution \citep{lipman2023flow,tong2024cfm}. The learned ODE trajectories can be curved even though the training interpolation in Eq.~\eqref{eq:path} is linear.

At the data endpoint, the regression input is the image itself. This gives the identity on which our classifier is based.
\begin{proposition}[Endpoint velocity identity]\label{prop:ordinary_endpoint}
The minimizer of $\E[\norm{f(X)-(X-Z)}^2/d]$ over square-integrable predictors $f$ satisfies
\begin{equation}
 v^*(x,1)=x-\E[Z\mid X=x],\qquad
 x-v^*(x,1)=\E[Z\mid X=x]
 \label{eq:general_endpoint}
\end{equation}
almost surely in $X$. In particular, when $Z$ and $X$ are independent and $\E[Z]=\mu$, the endpoint velocity is $x-\mu$.
\end{proposition}
\begin{proof}
Squared-error regression is minimized by the conditional expectation of its target. At the endpoint, $\E[X-Z\mid X=x]=x-\E[Z\mid X=x]$.
\end{proof}

Here $v^*(x,1)$ denotes the optimum of the endpoint regression problem. Continuous time sampling assigns zero probability to $t=1$, so the standard flow-matching loss does not explicitly constrain this endpoint value. We therefore add an endpoint loss in Section~\ref{sec:learning} to train the prediction used for classification.

%% file: sections/04_classification.tex
\section{Class-structured endpoint classification}
\label{sec:theory}

\subsection{Class-dependent source coupling}
Let $(X,Y)\sim p_{\mathrm{data}}$, where $Y\in\{1,\ldots,K\}$ is the class label. We associate each class with a fixed source centre $\mu_k$ and pair each labelled image with
\begin{equation}
 Z=\mu_Y+\sigma\epsilon,\qquad
 \epsilon\sim\Normal(0,I_d),\qquad \epsilon\perp(X,Y),\qquad \sigma>0.
 \label{eq:source}
\end{equation}
Thus, the source and image are sampled independently within each class: $Z\perp X\mid Y$. As illustrated in Figure~\ref{fig:framework}, the network receives only the current state and time, $v_\theta(u,t)$; labels are used to select the source component and to supervise the endpoint prediction.

We arrange the centres as a centred regular simplex with pairwise distance $\Delta>0$. Writing $M=[\mu_1,\ldots,\mu_K]\in\R^{d\times K}$, this geometry is characterized by
\begin{equation}
 M\mathbf1=0,\qquad
 M^\top M=\frac{\Delta^2}{2}\left(I_K-\frac{\mathbf1\mathbf1^\top}{K}\right),\qquad
 \norm{\mu_k}^2=\frac{\Delta^2(K-1)}{2K}.
 \label{eq:simplex}
\end{equation}
A simplex with $K$ vertices requires $d\geq K-1$. Its centres remain fixed during training.

\subsection{Posterior recovery and direct classification}
Define the endpoint prediction
\begin{equation}
 b_\theta(x)=x-v_\theta(x,1)
 \label{eq:representation}
\end{equation}
and let $\eta_k(x)=\Prob(Y=k\mid X=x)$ denote the class posterior probability. The class-dependent source coupling makes the optimal endpoint prediction informative about $Y$. The following recovery formula applies the geometry of simplex-coded least-squares classification \citep{mroueh2012simplex} to this endpoint identity.

\begin{proposition}[Class posterior recovery]\label{prop:endpoint}
Under Eq.~\eqref{eq:source}, the optimal endpoint prediction is
\begin{equation}
 b^*(x)=x-v^*(x,1)=\E[\mu_Y\mid X=x]=M\eta(x).
 \label{eq:barycentre}
\end{equation}
For the regular simplex in Eq.~\eqref{eq:simplex}, the class posteriors are recovered by
\begin{equation}
 \eta_k(x)=\frac1K+\frac{2}{\Delta^2}\mu_k^\top b^*(x).
 \label{eq:posterior}
\end{equation}
\end{proposition}
\begin{proof}
The source noise has conditional mean zero, so $\E[Z\mid X]=\E[\mu_Y\mid X]$. Proposition~\ref{prop:ordinary_endpoint} then gives Eq.~\eqref{eq:barycentre}. Multiplying $b^*=M\eta$ by $M^\top$ and using Eq.~\eqref{eq:simplex} with $\mathbf1^\top\eta=1$ yields $\mu_k^\top b^*=(\Delta^2/2)(\eta_k-1/K)$.
\end{proof}

This relationship leads to the direct classifier
\begin{equation}
 \widehat y(x)=\argmax_k\mu_k^\top b_\theta(x)
 =\argmin_k\norm{b_\theta(x)-\mu_k}^2.
 \label{eq:direct}
\end{equation}
The two rules agree because all centres have the same norm. Classification therefore requires one velocity-network evaluation followed by comparison with the fixed centres. At $b_\theta=b^*$, it selects a class with maximum posterior probability and is Bayes-optimal. Equation~\eqref{eq:posterior} recovers the posterior under the labelled data distribution at the population optimum. An approximate prediction need not yield valid or calibrated probabilities.

\subsection{Classification error and endpoint prediction error}
We train the endpoint prediction using the squared loss
\begin{equation}
 \Lep(\theta)=\E_{X,Y}\left[\frac1d\norm{b_\theta(X)-\mu_Y}^2\right].
 \label{eq:endpoint_loss}
\end{equation}
Its population minimizer is $b^*(x)=\E[\mu_Y\mid X=x]$. The following population bound is the simplex least-squares comparison inequality \citep[Theorem 1]{mroueh2012simplex}, expressed in terms of the centre separation $\Delta$ and the per-coordinate endpoint loss. We include a short derivation for completeness.

\begin{corollary}[Classification-error bound]\label{cor:regret}
Let $R(\widehat y)=\Prob(\widehat y(X)\ne Y)$ and let $R^*$ be the Bayes classification error. Set $e(x)=b_\theta(x)-b^*(x)$ and denote the minimum population endpoint loss by $\Lep^*$. Then
\begin{equation}
 R(\widehat y)-R^*
 \leq\frac{2}{\Delta}\E\norm{e(X)}
 \leq\frac{2}{\Delta}\sqrt{d\bigl(\Lep(\theta)-\Lep^*\bigr)}.
 \label{eq:regret}
\end{equation}
\end{corollary}
\begin{proof}
For a Bayes class $k$ and the predicted class $j=\widehat y(x)$, Eq.~\eqref{eq:direct} gives $(\mu_k-\mu_j)^\top b_\theta(x)\leq0$. Hence
\[
 \begin{aligned}
 \frac{\Delta^2}{2}\bigl(\eta_k(x)-\eta_j(x)\bigr)
 &=(\mu_k-\mu_j)^\top b^*(x)\\
 &\leq(\mu_j-\mu_k)^\top e(x)
 \leq\Delta\norm{e(x)}.
 \end{aligned}
\]
Taking expectations proves the first inequality. The conditional-mean property gives $d(\Lep(\theta)-\Lep^*)=\E\norm{e(X)}^2$; applying Cauchy--Schwarz proves the second.
\end{proof}

%% file: sections/05_learning.tex
\section{Learning and using the shared velocity field}
\label{sec:learning}

\subsection{Endpoint supervision and the joint objective}
The endpoint loss in Eq.~\eqref{eq:endpoint_loss} encourages $b_\theta(X)$ to approach the class centre $\mu_Y$. Equivalently, it trains $v_\theta(X,1)$ toward the deterministic target $X-\mu_Y$. Averaging out the source noise at the endpoint preserves the population optimum.

\begin{proposition}[Deterministic endpoint target]\label{prop:noisefree}
For the source in Eq.~\eqref{eq:source},
\begin{equation}
 \E\left[\frac1d\norm{v_\theta(X,1)-(X-Z)}^2\right]
 =\Lep(\theta)+\sigma^2.
 \label{eq:rb}
\end{equation}
Thus, endpoint regression with target $X-Z$ and endpoint regression with target $X-\mu_Y$ have the same minimizers.
\end{proposition}
\begin{proof}
The regression residual is $v_\theta(X,1)-(X-Z)=\mu_Y-b_\theta(X)+\sigma\epsilon$. Expanding its squared norm, the cross term has expectation zero and $\E\norm{\epsilon}^2=d$.
\end{proof}

The source noise remains part of flow matching at intermediate times, where it affects both the input $X_t$ and the target $X-Z$. We combine the two objectives as
\begin{equation}
 \mathcal L(\theta)=\Lfm(\theta;\rho)+\lambda\Lep(\theta),\qquad \lambda\geq0.
 \label{eq:joint}
\end{equation}
The weight $\lambda$, which may be scheduled during training, controls the strength of endpoint supervision. Both terms update the same velocity network. Algorithm~\ref{alg:training} summarizes the training procedure.

\begin{algorithm}[htbp]
\caption{Training the shared velocity network}
\label{alg:training}
\small
\textbf{Inputs:} Labelled training data; fixed simplex centres $\{\mu_k\}_{k=1}^K$; source scale $\sigma$; time distribution $\rho$; endpoint weight $\lambda$.\\
For each labelled minibatch $\{(x_i,y_i)\}_{i=1}^{B}$, with the chosen training transforms already applied:
\begin{enumerate}
 \setlength{\itemsep}{2pt}
 \setlength{\parskip}{0pt}
 \item Independently draw $\epsilon_i\sim\Normal(0,I_d)$ and $t_i\sim\rho$ for each image.
 \item Form $z_i=\mu_{y_i}+\sigma\epsilon_i$ and $u_i=(1-t_i)z_i+t_ix_i$.
 \item Evaluate the two losses:
 \begin{align*}
  \ell_{\mathrm{FM}}&=\frac1{Bd}\sum_{i=1}^{B}\norm{v_\theta(u_i,t_i)-(x_i-z_i)}^2,\\
  \ell_{\mathrm{EP}}&=\frac1{Bd}\sum_{i=1}^{B}\norm{x_i-v_\theta(x_i,1)-\mu_{y_i}}^2.
 \end{align*}
 \item Update $\theta$ using the gradient of $\ell_{\mathrm{FM}}+\lambda\ell_{\mathrm{EP}}$.
\end{enumerate}
\end{algorithm}

\subsection{Image classification and generation}
For classification, the trained network is evaluated once at the data endpoint. The resulting class-centre estimate $b_\theta(x)=x-v_\theta(x,1)$ is compared with the fixed centres using Eq.~\eqref{eq:direct}. Algebraically, $x-v_\theta(x,1)$ is a single explicit Euler step from $t=1$ to $t=0$. The classification rule follows from Eq.~\eqref{eq:barycentre} and does not require this step to approximate the full inverse trajectory accurately.

For generation from the source component associated with class $k$, we draw $z\sim\Normal(\mu_k,\sigma^2I_d)$ and integrate the same network forward in time:
\begin{equation}
 \frac{dH_t}{dt}=v_\theta(H_t,t),\qquad H_0=z,\qquad G_\theta(z)=H_1.
 \label{eq:generate}
\end{equation}
The desired class determines the source component; the class label is not an input to the velocity field. Flow matching transports the overall source mixture to the data distribution. This marginal transport does not guarantee that each component maps to the corresponding class distribution. We therefore report aggregate generation quality and illustrate component-wise samples. We also use independent classifiers to assess class agreement in Section~\ref{sec:class_agreement}.

\begin{algorithm}[htbp]
\caption{Classification and generation with one velocity network}
\label{alg:inference}
\small
\textbf{Classification of an image $x$:}
\begin{enumerate}
 \setlength{\itemsep}{2pt}
 \setlength{\parskip}{0pt}
 \item Compute $b=x-v_\theta(x,1)$.
 \item Return $\widehat y=\argmax_k\mu_k^\top b$.
\end{enumerate}
\textbf{Generation from source component $k$:}
\begin{enumerate}
 \setlength{\itemsep}{2pt}
 \setlength{\parskip}{0pt}
 \item Draw $\epsilon\sim\Normal(0,I_d)$ and set $z=\mu_k+\sigma\epsilon$.
 \item Numerically integrate Eq.~\eqref{eq:generate} from $t=0$ to $t=1$ and return $H_1$.
\end{enumerate}
\end{algorithm}

%% file: sections/05_experiments.tex
\section{Experiments}
\label{sec:experiments}
We evaluate classification and generation using the same learned velocity field on MNIST and CIFAR-10. We also examine observed performance across endpoint-supervised training, source scales and training-image augmentation.

\subsection{Experimental setup}
\label{sec:setup}
MNIST uses the first 5,000 official-training images of each digit for optimization. In the main MNIST experiment, the FM-only model is first trained, with the checkpoint selected by inverse-flow accuracy on a fixed 500-image validation monitor from the remaining official-training images (within a 1,000-image validation subset). Joint training uses the same 50,000 training images and the full 10,000-image complement for validation. CIFAR-10 uses all 50,000 official-training images. Both datasets are evaluated on their separate official 10,000-image test sets and scaled to $[-1,1]$ \citep{lecun1998mnist,krizhevsky2009cifar}. The velocity networks are TinyUNet-64 for MNIST and TinyUNet-96 for CIFAR-10, with 3,589,313 and 7,941,187 trainable parameters, respectively. Each network uses two downsampling and upsampling stages, time-conditioned residual blocks and bottleneck self-attention. Labels are not network inputs, and the source centres are fixed at pairwise distance $\Delta=8$.

The MNIST joint-training stage starts from an FM-only checkpoint at epoch 575 and uses source standard deviation $\sigma=0.03125$, learning rate $10^{-5}$, endpoint weight 0.2 and no image augmentation. We evaluate the validation-selected epoch-125 checkpoint and the epoch-150 checkpoint of this continuation. The direct validation accuracy at epoch 125 is 99.03\%; ties in validation accuracy are resolved by lower training accuracy, then earlier epoch. The CIFAR-10 source-scale runs use 500 joint-training epochs, uniform time sampling, AdamW with learning rate $10^{-4}$ and batch size 128. Their endpoint weight stays at 0.2 for the first 100 epochs and then decreases to 0.05 over 400 epochs by cosine decay. A separate original-image run uses a fixed endpoint weight of 0.2. Image augmentation consists of random crops after four-pixel reflect padding and horizontal flips with probability 0.5.

The main CIFAR-10 checkpoint uses $\sigma=0.5$: 500 augmented joint-training epochs are followed by 50 original-image epochs with learning rate $3\times10^{-5}$ and endpoint weight 0.05. This checkpoint was fixed before its separate Clean-FID-50K evaluation.

\paragraph{Scope of model selection.} Each configuration was trained with one seed. CIFAR-10 runs use all official-training images and have no separate validation split. Although MNIST checkpoint selection within the recorded joint-training run uses internal validation, official-test accuracy and test-reference FID were monitored during exploration of configurations and continuation lengths. The comparisons describe the evaluated checkpoints. Appendix~\ref{app:implementation} specifies the architecture, source construction, optimization and sampling protocols.

\subsection{Evaluation}
\label{sec:protocol}
Unless otherwise stated, classification uses the direct rule in Eq.~\eqref{eq:direct}, requiring one velocity-network evaluation. Training accuracy is measured on unaugmented images, and test evaluation uses original images without test-time augmentation. Generation uses 50 classical RK4 steps, requiring 200 velocity-network evaluations.

Fr\'echet Inception Distance (FID) compares Gaussian approximations to the feature distributions of real and generated images \citep{heusel2017ttur}. Its numerical estimate depends on sample count and image preprocessing \citep{chong2020fid,parmar2022clean}. We therefore distinguish the two evaluation protocols below.

\paragraph{FID-10K.}
The checkpoint comparisons use 10,000 generated images, balanced across source components, and the official 10,000 test images as reference. FID is computed with TorchMetrics' 2048-dimensional Inception features. Within each comparison we reuse the component labels and standard Gaussian noise draws and apply RK4-50 sampling. MNIST grayscale images are repeated into three channels before feature extraction.

\paragraph{Clean-FID-50K.}
The main CIFAR-10 checkpoint is additionally evaluated with 50,000 generated images, 5,000 per source component, against the official CIFAR-10 training-reference statistics. Samples are generated with base seed 2027 (a separate seed for each source component) and saved at their native $32\times32$ RGB resolution for evaluation. Clean-FID in clean mode gives a score of \textbf{28.9848} \citep{parmar2022clean}. This protocol differs from FID-10K in sample count, reference images and feature processing; the two scores are reported separately \citep{chong2020fid,parmar2022clean}. Both metrics assess aggregate image distributions. They do not independently measure whether a generated image belongs to the class associated with its source component.

\subsection{Classification and generation from one checkpoint}
\label{sec:same_checkpoint}
\begin{table}[htbp]
\centering
\caption{Classification and generation from the same checkpoint. Accuracy uses the official 10,000-image test set. FID-10K and Clean-FID-50K use different protocols; a dash denotes a metric that was not measured. NFE is the number of velocity-network evaluations.}
\label{tab:main}
\small
\begin{tabular}{lrrrrr}
\toprule
Dataset & Params. & Accuracy $\uparrow$ & FID-10K $\downarrow$ & Clean-FID-50K $\downarrow$ & NFE: cls./gen.\\
\midrule
MNIST & 3.59M & 99.08\% & 5.24 & -- & 1 / 200\\
CIFAR-10 & 7.94M & 83.20\% & 28.77 & \textbf{28.98} & 1 / 200\\
\bottomrule
\end{tabular}
\end{table}

Table~\ref{tab:main} summarizes the main results. MNIST reaches 99.08\% test accuracy and FID-10K 5.24. CIFAR-10 reaches 83.20\% test accuracy and Clean-FID-50K 28.98 using the same frozen continuation checkpoint. These results demonstrate that one trained field supports both direct recognition and image generation.

\begin{figure}[t]
 \centering
 \includegraphics[width=0.73\textwidth]{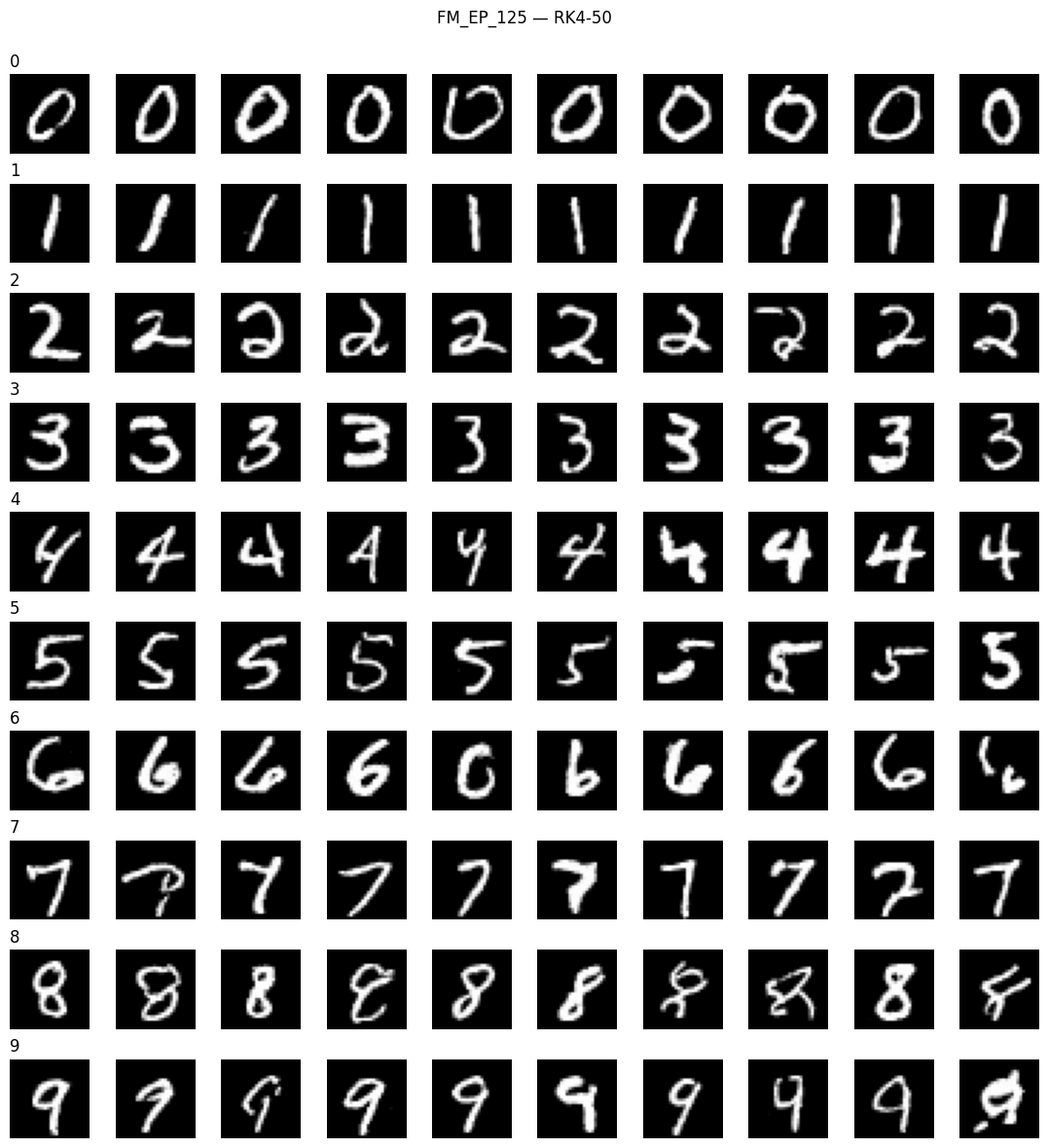}
 \caption{MNIST images generated by the checkpoint with 99.08\% test accuracy and FID-10K 5.24. Rows identify the source components associated with digits 0--9, with ten samples per component. The fixed-seed grid is shown without manual sample selection.}
 \label{fig:mnist_samples}
\end{figure}

\begin{figure}[t]
 \centering
 \includegraphics[width=0.88\textwidth]{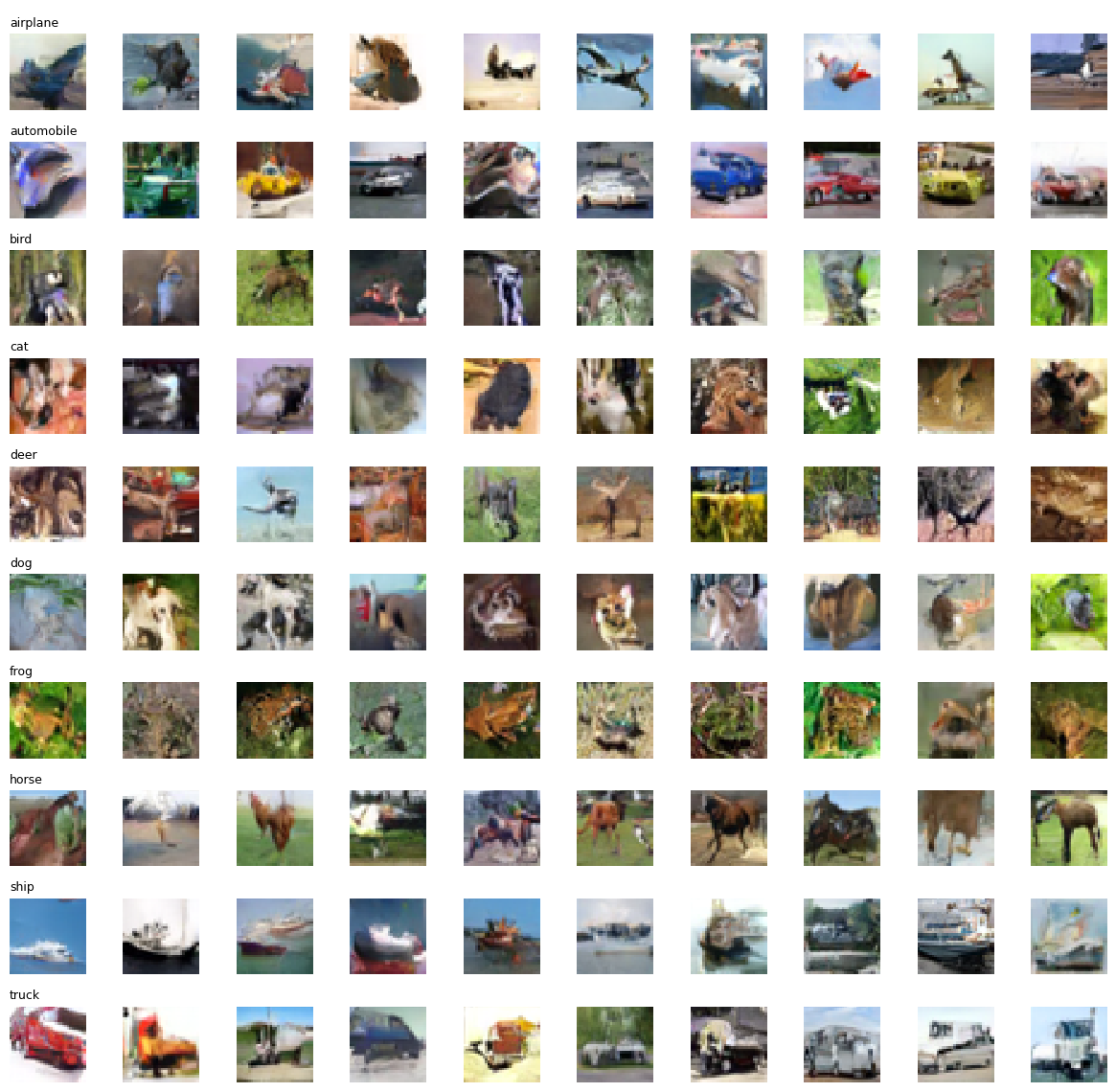}
 \caption{CIFAR-10 images generated by the checkpoint with 83.20\% test accuracy and Clean-FID-50K 28.98. Rows identify source components associated with airplane, automobile, bird, cat, deer, dog, frog, horse, ship and truck, with ten samples per component. The fixed-seed grid is shown without manual sample selection.}
 \label{fig:cifar_samples}
\end{figure}

Figures~\ref{fig:mnist_samples} and~\ref{fig:cifar_samples} show the fixed sample grids from these evaluations, with ten images per source component and no manual sample selection. MNIST samples show recognizable digits. CIFAR-10 samples show variation within rows, together with some ambiguous images. These grids provide qualitative illustrations of component-wise generation.

\subsection{Endpoint-supervised training}
\label{sec:objective_evidence}
\begin{table}[htbp]
\centering
\caption{MNIST checkpoints under a common test-reference FID-10K protocol. The continuations add joint FM and endpoint training to the FM-only checkpoint. Each row evaluates one frozen field on both tasks, without a cross-entropy training loss.}
\label{tab:mnist}
\begin{tabular}{lrr}
\toprule
Checkpoint & Test accuracy (\%) $\uparrow$ & FID-10K $\downarrow$\\
\midrule
FM-only, epoch 575 & 97.10 & 7.03244\\
FM575 + 125 joint epochs & \textbf{99.08} & \textbf{5.24121}\\
FM575 + 150 joint epochs & 99.01 & 5.63075\\
\bottomrule
\end{tabular}
\end{table}

After 125 joint-training epochs, MNIST test accuracy increases by 1.98 percentage points and FID-10K decreases from 7.03244 to 5.24121 (Table~\ref{tab:mnist}). Both measured outcomes improve between these checkpoints. Extending the continuation to 150 epochs gives slightly lower test accuracy and higher FID. This before--after comparison includes additional FM optimization as well as endpoint supervision, so the improvement cannot be attributed to the endpoint term alone.

\subsection{Source scale and observed tradeoffs}
\begin{table}[htbp]
\centering
\caption{CIFAR-10 configurations using TinyUNet-96, fixed centre separation $\Delta=8$ and the common test-reference FID-10K protocol. Scheduled endpoint weights decrease from 0.2 to 0.05 as described in the setup. Accuracy and FID in each row come from the same checkpoint. Only the final row also has a Clean-FID-50K measurement.}
\label{tab:config}
\small
\begin{tabular}{rllrrr}
\toprule
$\sigma$ & Training images & Endpoint weight & Train (\%) & Test (\%) & FID-10K\\
\midrule
0.0625 & 500 augmented epochs & Scheduled & 96.93 & 87.74 & 49.7622\\
0.125 & 500 augmented epochs & Scheduled & 91.51 & 85.99 & 41.3759\\
0.5 & 500 augmented epochs & Scheduled & 90.00 & 83.60 & 42.2383\\
0.25 & 500 original-image epochs & Fixed 0.2 & 99.59 & 68.91 & 31.7510\\
0.5 & 500 augmented + 50 original & Scheduled, then 0.05 & 97.22 & 83.20 & \textbf{28.7672}\\
\bottomrule
\end{tabular}
\end{table}

The first three rows of Table~\ref{tab:config} vary the source standard deviation while retaining the architecture, centre separation, image augmentation and training schedule. Increasing $\sigma$ from 0.0625 to 0.125 lowers final FID-10K by 8.39 points and test accuracy by 1.75 percentage points. Increasing it further to 0.5 gives a slightly higher final FID and lower accuracy. In this run, FID varies non-monotonically with $\sigma$. Among these three configurations, $\sigma=0.0625$ gives the highest classification accuracy, whereas $\sigma=0.125$ gives the lowest FID.

\begin{figure}[t]
\centering
\includegraphics[width=0.86\textwidth]{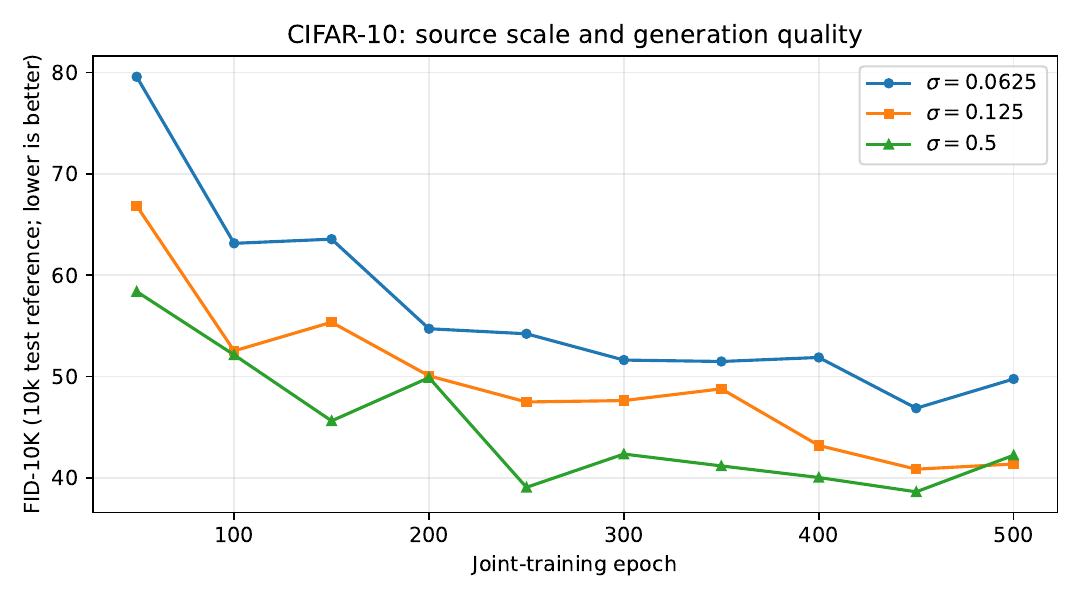}
\caption{FID-10K measured at 50-epoch intervals for augmented, jointly trained CIFAR-10 models with uniform time sampling. The architecture, centre separation and endpoint-weight schedule are fixed; source standard deviation varies. Lines connect measured checkpoints from individual runs.}
\label{fig:sigma_fid}
\end{figure}

\begin{figure}[t]
\centering
\includegraphics[width=0.90\textwidth]{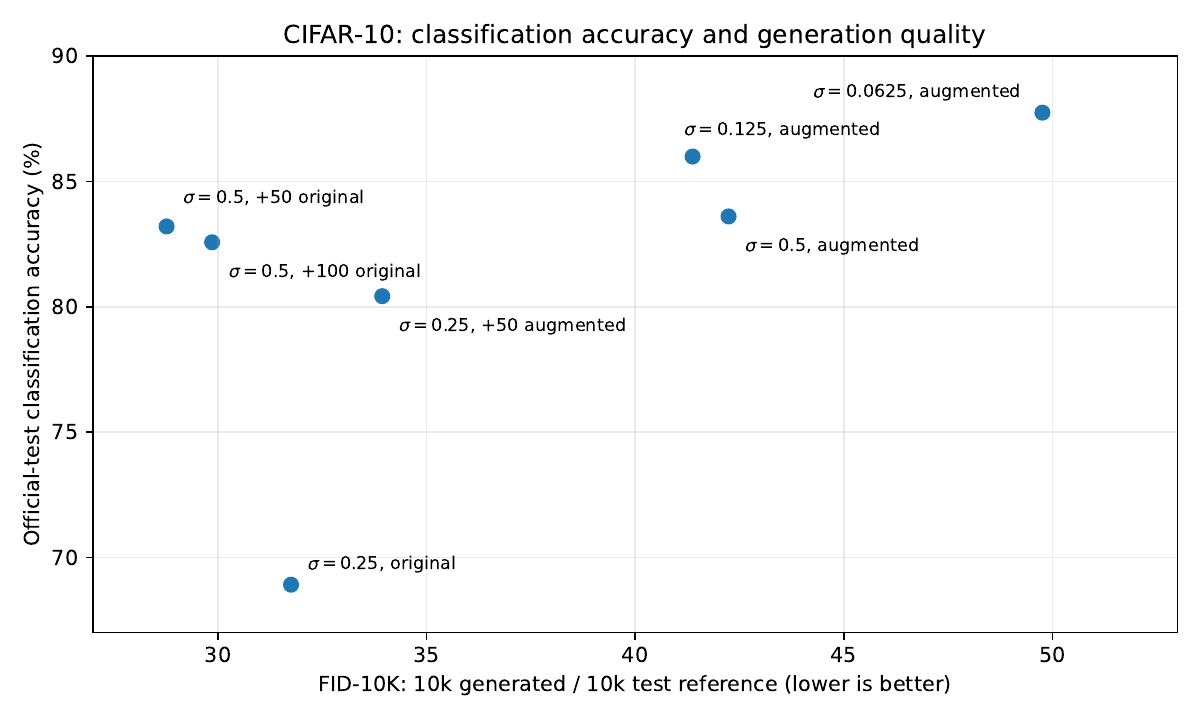}
\caption{CIFAR-10 classification accuracy and FID-10K for the evaluated configurations. Higher accuracy and lower FID are preferred. Labels identify source standard deviation and training-image transformations. The plot uses the common test-reference FID-10K protocol throughout.}
\label{fig:tradeoff}
\end{figure}

Figure~\ref{fig:sigma_fid} shows the corresponding FID trajectories. Figure~\ref{fig:tradeoff} places the final configurations on a common accuracy--FID plot. Each point uses one checkpoint for both coordinates and the same FID-10K protocol.

\Needspace{4\baselineskip}
\subsection{Continuation with changed image augmentation}
\begin{table}[htbp]
\centering
\caption{CIFAR-10 continuations with a change in training-image augmentation and learning rate $3\times10^{-5}$. Each pair starts from its own parent checkpoint. The two pairs differ in source scale, endpoint weight and training history.}
\label{tab:continuation}
\small
\begin{tabular}{llrrr}
\toprule
Source / transition & Checkpoint & Train (\%) & Test (\%) & FID-10K\\
\midrule
$\sigma=0.25$, add augmentation & Original-image parent & 99.59 & 68.91 & 31.7510\\
 & +50 augmented epochs & 94.18 & 80.42 & 33.9371\\
\midrule
$\sigma=0.5$, remove augmentation & Augmented parent & 90.00 & 83.60 & 42.2383\\
 & +50 original-image epochs & 97.22 & 83.20 & 28.7672\\
\bottomrule
\end{tabular}
\end{table}

The original-image $\sigma=0.25$ model has 99.59\% training accuracy and 68.91\% test accuracy. After 50 augmented epochs, test accuracy rises by 11.51 percentage points, training accuracy falls by 5.41 points and FID-10K increases by 2.19 (Table~\ref{tab:continuation}). For the augmented $\sigma=0.5$ model, 50 original-image epochs reduce FID-10K by 13.47 while test accuracy decreases by 0.40 percentage points. This latter continuation provides the main CIFAR-10 checkpoint. Extending it to 100 original-image epochs gives 98.13\% training accuracy, 82.57\% test accuracy and FID-10K 29.8590, below the 50-epoch result in test accuracy and above it in FID.

The two continuations retain endpoint weights of 0.2 and 0.05 for $\sigma=0.25$ and $\sigma=0.5$, respectively. They illustrate different changes in recognition and generation as the training-image distribution changes. Their outcomes also include further optimization and a learning-rate change, so they do not isolate augmentation as the sole cause. The observed changes are consistent with classification and generation favouring different training-image distributions.

\FloatBarrier
\begingroup

\subsection{Controlled ablations at fixed epochs}
\label{sec:controlled}
For the additional experiments in Sections~\ref{sec:controlled}--\ref{sec:inference_cost}, we repeated the training configurations in Table~\ref{tab:main} and evaluated them at the same epochs without reselecting checkpoints. Test accuracy was 0.07 percentage points lower on MNIST and 1.40 points lower on CIFAR-10. FID-10K decreased on both datasets, and CIFAR-10 Clean-FID-50K fell from 28.9848 to 27.6610. We use the repeated runs as baselines for the comparisons in Table~\ref{tab:controlled}. Each configuration uses one training seed. CIFAR-10 test results were visible during the original checkpoint selection. In a repeat of the three augmented runs in Table~\ref{tab:config}, the lowest FID-10K shifted from $\sigma=0.125$ to $\sigma=0.5$. At $\sigma=0.5$, the 50-epoch continuation without augmentation raised accuracy by 0.46 percentage points in the repeat and lowered it by 0.40 points in the main run.

\begin{table}[H]
\centering
\caption{Controlled continuations from a common checkpoint within each dataset. Each ablation changes one setting relative to the corresponding baseline. Test accuracy and FID-10K follow Section~\ref{sec:protocol}.}
\label{tab:controlled}
\small
\begin{tabular}{lllrcrr}
\toprule
Dataset & Continuation & Images & Learning rate & $\lambda$ & Test (\%) $\uparrow$ & FID-10K $\downarrow$\\
\midrule
MNIST & Baseline & Original & $10^{-5}$ & 0.20 & 99.01 & 5.15444\\
 & No endpoint loss & Original & $10^{-5}$ & 0 & 97.71 & 5.20118\\
\midrule
CIFAR-10 & Baseline & Original & $3\times10^{-5}$ & 0.05 & 81.80 & 27.64683\\
 & No endpoint loss & Original & $3\times10^{-5}$ & 0 & 76.53 & 28.97787\\
 & Retain augmentation & Augmented & $3\times10^{-5}$ & 0.05 & 82.73 & 35.45607\\
 & Higher learning rate & Original & $10^{-4}$ & 0.05 & 80.24 & 31.75336\\
\bottomrule
\end{tabular}
\end{table}

\paragraph{MNIST.} The 97.10\% in Table~\ref{tab:mnist} is the direct test accuracy. Inverse-flow accuracy served only to select the original FM checkpoint on the validation monitor. In the repeated run, 125 more FM-only epochs from epoch 575 raise direct accuracy from 96.69\% to 97.71\% and lower FID-10K from 6.71201 to 5.20118.

When we train from the same checkpoint for 125 epochs with $\lambda=0.20$, direct accuracy is 1.30 percentage points higher and FID-10K is 0.047 lower than with FM alone (Table~\ref{tab:controlled}). Continuous time sampling gives $\Prob(t=1)=0$, so only $\Lep$ directly supervises the field at the data endpoint. The FM-only result shows that direct classification is possible without explicit endpoint supervision. Labels still determine the source--image pairing.

\paragraph{CIFAR-10.} Each continuation adds 50 epochs to the same augmented $\sigma=0.5$ checkpoint at epoch 500. The parent already used endpoint supervision. This comparison tests the effect of retaining the endpoint loss on CIFAR-10, whereas the MNIST comparison tests the effect of introducing it after FM-only training. Setting $\lambda=0$ for the final 50 epochs lowers accuracy by 5.27 percentage points and raises FID-10K by 1.33. Relative to the same baseline, retaining augmentation raises accuracy by 0.93 points but increases FID-10K by 7.81. Raising the learning rate alone lowers accuracy by 1.56 points and increases FID-10K by 4.11.

\subsection{Direct and inverse classification on MNIST}
\label{sec:readouts}
As a separate diagnostic, we compare two classification rules at the same two MNIST checkpoints. The direct rule uses $x-v_\theta(x,1)$. The inverse rule integrates Eq.~\eqref{eq:generate} backwards from $H_1=x$ to $H_0$. Both select the nearest source centre. The direct rule uses one velocity evaluation and inversion uses 200 with 50 RK4 steps.

\begin{table}[H]
\centering
\caption{Paired predictions on all 10,000 MNIST test images in the repeated run. Agreement is the percentage of identical predictions. Synchronized totals on an NVIDIA L4 (FP32, batches of 200) exclude loading and input transfer.}
\label{tab:readouts}
\small
\begin{tabular}{lrrrrr}
\toprule
 & \multicolumn{2}{c}{Test accuracy (\%)} & & \multicolumn{2}{c}{Time (s)}\\
\cmidrule(lr){2-3}\cmidrule(lr){5-6}
Checkpoint & Direct & Inverse & Agreement (\%) & Direct & Inverse\\
\midrule
FM-only, epoch 575 & 96.69 & 96.14 & 98.91 & 1.391 & 172.319\\
FM575 + 125 joint epochs & 99.01 & 98.96 & 99.83 & 0.876 & 172.158\\
\bottomrule
\end{tabular}
\end{table}

At epoch 575, 75 images are classified correctly only by the direct rule and 20 only by inversion (two-sided exact McNemar test, $p=1.16\times10^{-8}$). After joint training these counts fall to eight and three ($p=0.227$). The two rules then disagree on 17 images. The difference after joint training was not statistically significant. This does not establish equivalence. The direct rule gives 0.05 percentage points higher accuracy and reduces classification time by a factor of approximately 197 (Table~\ref{tab:readouts}). The paired tests concern these images at fixed checkpoints and do not estimate variation across training seeds.

\subsection{Class agreement of generated images}
\label{sec:class_agreement}
For each baseline in Table~\ref{tab:controlled}, we generate 1,000 images per component using 50 RK4 steps and measure how often an external classifier assigns label $k$ to a sample from component $k$. These samples come from the repeated runs and are separate from the illustrative grids in Figures~\ref{fig:mnist_samples} and~\ref{fig:cifar_samples}. We fine-tune separate ResNet-18 classifiers from Torchvision's ImageNet-1K (V1) weights on real training images for three epochs on MNIST and six on CIFAR-10. We resize inputs to $224\times224$ and replicate the grayscale channel for MNIST.

\begin{table}[H]
\centering
\caption{External classification of 10,000 real and 10,000 generated images per dataset. Accuracy uses real test labels. Agreement uses the intended class. The last two columns give the range across components.}
\label{tab:class_agreement}
\small
\begin{tabular}{lrrrr}
\toprule
Dataset & Real accuracy & Generated agreement & Lowest & Highest\\
\midrule
MNIST & 99.64\% & 97.49\% & Digit 5 (95.6\%) & Digit 1 (99.2\%)\\
CIFAR-10 & 96.05\% & 65.28\% & Bird (36.4\%) & Truck (87.3\%)\\
\bottomrule
\end{tabular}
\end{table}

Agreement exceeds 95\% for every digit (Table~\ref{tab:class_agreement}). On CIFAR-10, the classifier recognizes 94.7\% of real birds and 93.4\% of real dogs, yet agreement for these components is only 36.4\% and 43.5\%, respectively. It labels 306 of 1,000 samples from the dog component as cats. Agreement complements aggregate FID but remains a proxy for class fidelity because the classifier can err on generated images.

\Needspace{8\baselineskip}
\subsection{Computational cost at inference}
\label{sec:inference_cost}
We compare the jointly trained MNIST checkpoint in Table~\ref{tab:readouts} with an adapted implementation of the ICPR workshop method of \citet{alsirhni2026inverse}. We time both methods on $28\times28$ images. The adapted method performs ten sequential guided Dormand--Prince inversions per image with guidance scale 2 and absolute and relative tolerances of $10^{-4}$. The ICPR paper specifies $32\times32$ images and tolerances of $10^{-5}$. We use the saved ICPR flow weights and reconstruct the logistic classifier for spectral slope and cosine similarity from the recorded standardization parameters and rounded coefficients.

\begin{table}[H]
\centering
\caption{Single-image inference on the same 100 MNIST test images (ten per digit, seed 42). We alternate method order after three warm-ups each. Synchronized FP32 timing on an NVIDIA L4 runs from a normalized GPU tensor to the host prediction. Counts include velocity-network parameters only.}
\label{tab:matched_cost}
\small
\begin{tabular}{lrrrr}
\toprule
Method & Parameters & Correct / 100 & Mean (ms) & Median (ms)\\
\midrule
ICPR (adapted), guided inversion & 1,039,937 & 93 & 6,444.525 & 6,449.759\\
Shared field, direct rule & 3,589,313 & 99 & 4.278 & 4.335\\
\bottomrule
\end{tabular}
\end{table}

The shared field has more parameters but avoids ten separate inversions. The ratio of mean latencies (ICPR to direct) is approximately $1{,}506$ for these implementations (Table~\ref{tab:matched_cost}). The published ICPR accuracy of 95.19\% and the 99.01\% in Table~\ref{tab:readouts} come from separate full-test evaluations under different protocols.

\begin{table}[H]
\centering
\caption{Median synchronized batch time divided by batch size (ms, NVIDIA L4). We time 20 synthetic batches after five warm-ups for classification and three batches after one warm-up for generation.}
\label{tab:task_cost}
\small
\begin{tabular}{lcrcrr}
\toprule
Task & Precision & Batch & NFE & MNIST & CIFAR-10\\
\midrule
Direct classification & FP32 & 1 & 1 & 4.061 & 3.975\\
Direct classification & BF16 & 256 & 1 & 0.064 & 0.164\\
Generation, RK4-50 & BF16 & 128 & 200 & 10.351 & 27.010\\
\bottomrule
\end{tabular}
\end{table}

At batch size 128, the two baseline fields generate approximately 97 MNIST and 37 CIFAR-10 images per second (Table~\ref{tab:task_cost}). These measurements cover inference and exclude training costs.
\par
\endgroup

%% file: sections/07_conclusions.tex
\section{Conclusions}
\label{sec:conclusions}
We have presented a flow-matching framework that performs image classification and generation with a single velocity network. The optimal velocity at the data endpoint determines the conditional expectation of the source. Class-dependent source coupling and regular-simplex source centres turn this identity into a direct classifier, while an explicit endpoint loss improves supervision for this task. Classification requires one velocity-network evaluation, and generation integrates the same learned field from a selected source component.

Experiments on MNIST and CIFAR-10 achieve classification accuracies of 99.08\% and 83.20\%, together with FID-10K 5.24 and Clean-FID-50K 28.98, respectively. Each accuracy--FID pair uses the same trained network. The additional experiments illustrate differing accuracy--FID tradeoffs across source scales and training configurations, including joint continuation of an FM-only model.

The present evaluation establishes this capability on small image benchmarks. The single-seed, exploratory experiments describe the evaluated models rather than test-blind comparisons between training procedures. Aggregate FID does not establish class-wise fidelity. In the repeated runs, independent classifiers agreed with the requested class for 97.49\% of generated MNIST images and 65.28\% of generated CIFAR-10 images. Class control therefore remains a challenge on CIFAR-10. Extending the framework to larger datasets and higher-resolution images, improving control over generated classes, and studying how source geometry can support more complex class structure are natural directions for future work. These extensions can build on the direct connection between endpoint velocity and classification developed here.

\section*{Declaration of LLM use}
Under the authors' direction, large language models (LLMs) were used to explore research ideas, generate code and assist with drafting and revising the manuscript. The authors take full responsibility for the content of this paper.

%% file: sections/08_appendix.tex
\appendix
\section{Implementation and reproducibility}
\label{app:implementation}
This appendix documents the experimental configurations underlying the reported measurements; it does not introduce additional experiments. All reported numerical results use the existing training and evaluation records.

\subsection{Time convention and source construction}
The implementation notebooks use time $s=0$ at the image and $s=1$ at the source. If $w_\theta(u,s)$ denotes their velocity output, the convention in the paper is $t=1-s$ and $v_\theta(u,t)=-w_\theta(u,1-t)$. Consequently, the notebook classifier $x+w_\theta(x,0)$ is exactly the representation $x-v_\theta(x,1)$ used here. Notebook generation integrates from $s=1$ to $s=0$, equivalent to forward generation from $t=0$ to $t=1$.

Both datasets use ten source components. For image dimension $d$, the implementation samples a $d\times K$ standard-normal matrix with a CPU PyTorch generator seeded at 31415 and computes its reduced QR factorization to obtain orthonormal columns $Q$. The fixed centre matrix (columns are centres) is
\[
 M=\frac{\Delta}{\sqrt{2}}Q\left(I_K-\frac{\mathbf1\mathbf1^\top}{K}\right),\qquad \Delta=8.
\]
The QR and centre construction use float64; the centres are stored as float32 buffers and reshaped to the image dimensions. Their common norm is $8\sqrt{9/20}$, and the simplex has rank nine. The standard deviations used in the reported experiments are specified in the main text and Table~\ref{tab:recipes}; the constructor's dimensionless separation argument equals $\Delta/\sigma$. Gaussian noise is sampled independently for each training example. The source buffers are saved with every checkpoint and restored for evaluation. The MNIST training subset and full CIFAR-10 training set are class-balanced, and generation uses equal numbers of draws from the ten components.

\subsection{Velocity network architecture}
Both networks use the same TinyUNetShared architecture, with input/output channels $c=1$ for MNIST and $c=3$ for CIFAR-10 and base width $b=64$ and $96$, respectively. Neither network receives a label. All spatial convolutions use biases. There are no skip connections between the encoder and decoder. Residual additions occur in the four residual blocks and in the bottleneck attention module. Table~\ref{tab:architecture} gives the sequential backbone.
\begin{table}[h]
\centering\small
\caption{Shared velocity architecture. GN is group normalization with eight groups. The four residual blocks are described below.}
\label{tab:architecture}
\begin{tabular}{lll}
\toprule
Stage & Operation & Output channels \\
\midrule
Input & $3\times3$ conv., stride 1, padding 1 & $b$ \\
Down 1 & $4\times4$ conv., stride 2, padding 1; residual block & $2b$ \\
Down 2 & $4\times4$ conv., stride 2, padding 1; residual block & $4b$ \\
Bottleneck & Four-head spatial self-attention & $4b$ \\
Up 1 & $4\times4$ transposed conv., stride 2, padding 1; residual block & $2b$ \\
Up 2 & $4\times4$ transposed conv., stride 2, padding 1; residual block & $b$ \\
Output & GN, SiLU, $3\times3$ conv., stride 1, padding 1 & $c$ \\
\bottomrule
\end{tabular}
\end{table}

The time embedding concatenates sine and cosine features at 32 frequencies logarithmically spaced from 1 to 1000, followed by an MLP of widths $64\to128\to64$ with SiLU between the two linear layers. Each residual block contains two successive GN--SiLU--$3\times3$ convolution operations, each followed by time-dependent feature-wise affine modulation. For $C$ channels, separate linear maps $\mathbb R^{64}\to\mathbb R^{2C}$ yield modulation coefficients $(\gamma,\beta)$, applied as $(1+\gamma)h+\beta$ per channel. The block adds its input to the result. Bottleneck attention applies GN, a $1\times1$ projection to queries, keys and values, scaled dot-product attention across spatial positions with four heads, a $1\times1$ output projection and a residual addition. The final convolution's weights and biases are initialized to zero. The model has 3,589,313 trainable parameters for MNIST and 7,941,187 for CIFAR-10.

\subsection{Training configurations}
Images are converted to floating point and normalized by $(x-0.5)/0.5$ after conversion to $[0,1]$. Optimization uses shuffled minibatches of 128 images and AdamW with $(\beta_1,\beta_2)=(0.9,0.99)$ and weight decay 0.01. MNIST FM-only training uses no gradient clipping; the joint MNIST stage and CIFAR-10 runs clip the gradient norm at 1. CIFAR-10 uses bfloat16 autocasting and accumulates gradients across microbatches of at most 64, weighted by their proportions in the minibatch; losses are computed in float32. The MNIST training code uses float32. The main objective has no cross-entropy term. Table~\ref{tab:recipes} summarizes the recorded training schedules in the paper's time convention. The source orientation seed is fixed at 31415 in all configurations. Augmentation, when enabled, uses a random $32\times32$ crop after reflection padding by four pixels, and horizontal flipping with probability 0.5; evaluation uses original images.

\begin{table}[h]
\centering\footnotesize
\caption{Training configurations associated with the reported experiments. U is uniform time sampling. The scheduled endpoint coefficient is 0.20 through epoch 100, then $0.05+0.075[1+\cos(\pi(e-100)/400)]$ for epochs $100<e\le500$.}
\label{tab:recipes}
\begin{tabularx}{\textwidth}{@{}Xrllllr@{}}
\toprule
Stage & Epochs & $\sigma$ & Time & LR & $\lambda$ & Seed \\
\midrule
MNIST FM-only & 1000 & 0.03125 & U & $10^{-4}$ & 0 & 42 \\
MNIST joint, from FM575 & 150 & 0.03125 & U & $10^{-5}$ & 0.20 & 20261102 \\
CIFAR-10 joint, augmented & 500 & 0.0625 & U & $10^{-4}$ & Scheduled & 42 \\
CIFAR-10 joint, augmented & 500 & 0.125 & U & $10^{-4}$ & Scheduled & 42 \\
CIFAR-10 joint, augmented & 500 & 0.5 & U & $10^{-4}$ & Scheduled & 42 \\
CIFAR-10 joint, original images & 500 & 0.25 & U & $10^{-4}$ & 0.20 & 42 \\
CIFAR-10, add augmentation & 100 & 0.25 & U & $3\times10^{-5}$ & 0.20 & 42 \\
CIFAR-10, remove augmentation & 100 & 0.5 & U & $3\times10^{-5}$ & 0.05 & 42 \\
\bottomrule
\end{tabularx}
\end{table}

\Needspace{10\baselineskip}
\paragraph{MNIST.} The first 5,000 examples of each digit in the original training order constitute the training subset. The next 100 examples per class form the original validation subset, with its first 50 per class serving as the monitor. In the main experiment, inverse-flow classification accuracy on this monitor is evaluated during FM-only training at epoch 1 and every 25 epochs thereafter; strictly improved accuracy determines the selected checkpoint (epoch 575). The joint stage restores this model and the identical source and split, uses a fresh AdamW optimizer, and expands validation to the complete complement of the original training subset. The joint stage records direct accuracy every five epochs and chooses the best checkpoint by validation accuracy, resolving ties by lower training accuracy and then earlier epoch. The selected checkpoint is epoch 125 (99.03\% validation accuracy), and epoch 150 is the fixed end of this stage. Both use only FM and endpoint loss; subsequent exploratory training involving cross-entropy is not included in the reported results.

\paragraph{CIFAR-10.} The source-scale runs start from independent random initialization using the same training seed and 500-epoch schedule. The continuation experiments start from their respective 500-epoch joint-training parent checkpoints and restore the source and model buffers. The continuation code restores the parent's optimizer state when available and replaces the learning rate. Direct train/test accuracy is recorded every five epochs; FID and model snapshots are recorded every 50 epochs. For the main generation--classification operating point, the $\sigma=0.5$ continuation is evaluated after 50 additional epochs without augmentation.

\subsection{Evaluation and checkpoint identity}
Our direct classifier uses one endpoint evaluation and fixed centre scores. For the controlled comparisons in Table~\ref{tab:controlled}, we fix the continuation length at 125 epochs from the MNIST FM-only checkpoint at epoch 575 and 50 epochs from the augmented CIFAR-10 checkpoint at epoch 500. For image generation, classical RK4 uses 50 steps (200 velocity calls per generated image), with no clipping inside the trajectory. The final image is clipped to $[-1,1]$, mapped to $[0,255]$, rounded and converted to uint8 for FID. MNIST FID-10K draws 1,000 samples per component with CPU source-noise seed 542, and reuses identical source samples across the three frozen checkpoints. CIFAR-10 FID-10K draws 1,000 samples per component with generation seed $42+22222$, shuffles the component order with CPU seed $42+123456$, and resets the generation stream for each checkpoint. TorchMetrics uses 2048-dimensional Inception features with normalization disabled for uint8 input and the complete official test split as the real reference. MNIST grayscale images are replicated into three channels. Generation evaluations use bfloat16 network forwards and float32 RK4 state accumulation.

For Clean-FID-50K, the evaluation notebook loads the $\sigma=0.5$ non-augmented continuation checkpoint at local epoch 50, restores its source buffers and verifies the source standard deviation, centre separation and model parameter count before evaluation. It draws 5,000 samples from each component $k\in\{0,\ldots,9\}$ with a separate seed $2027+100003k$, generates in batches of 128, writes native-resolution RGB PNGs and evaluates Clean-FID in clean mode with CIFAR-10 training-reference statistics. The continuation log records 83.20\% test accuracy and FID-10K 28.7672 at epoch 50. The separate evaluation of that saved checkpoint yielded Clean-FID-50K 28.9848. Figure~\ref{fig:cifar_samples} shows the first ten images generated per component for this evaluation. The two FID scores use different reference sets and preprocessing.

\paragraph{Independent classifiers.} For the class-agreement evaluation in Section~\ref{sec:class_agreement}, we fine-tune each ResNet-18 on the full official training set (60,000 MNIST or 50,000 CIFAR-10 images). We use cross-entropy, SGD with Nesterov momentum 0.9, weight decay $5\times10^{-4}$, batch size 128 and seed 2027. The learning rate starts at 0.01 and follows a cosine schedule over all updates. We use random crops after two-pixel zero padding for MNIST and the augmentation in Section~\ref{sec:setup} for CIFAR-10. We resize images by bilinear interpolation and apply ImageNet normalization.